%% file: main.tex
\def\CameraReady{}
\documentclass[conference]{IEEEtran}

\usepackage{cite}
\usepackage{amsmath,amssymb}
\usepackage{graphicx}
\usepackage{booktabs}
\usepackage{multirow}
\usepackage{xcolor}
\usepackage{url}

\graphicspath{{figures/}}

\input{tables/numbers}

\newif\ifcameraready
\ifdefined\CameraReady \camerareadytrue \else \camerareadyfalse \fi

\begin{document}

\title{Identity Leakage in Near-Infrared Eye Images for Driver Monitoring}

\ifcameraready
\author{\IEEEauthorblockN{Goran Ore\v{s}ki}
\IEEEauthorblockA{Juraj Dobrila University of Pula\\ Pula, Croatia\\ goreski@unipu.hr}}
\else
\author{}
\fi

\maketitle

\begin{abstract}
Driver-monitoring systems record near-infrared (NIR) images of the driver's eyes to detect eye closure and drowsiness, and such systems are becoming mandatory in new vehicles. We ask how much these eye crops reveal about who the driver is. On two NIR datasets, MRL Eye and LPW, we attack eye images with closed-set identification and open-set verification, separately for open and closed eyes, with and without glasses, across recordings, and at the resolutions eye-state models use. Within a session, a retrained attacker identifies \MrlWithinSixtyFour\% of MRL eye crops among 31 people (chance \MrlWithinChance\%), still \MrlWithinEight\% at $8\times8$ pixels, and closed eyes as well as open ones. Across recordings made at different places, it identifies \LpwRecordingsSixtyFour\% of LPW frames among 22 people (chance \LpwRecordingsChance\%), where acquisition statistics alone reach \LpwRecordingsCues\%. An eye-state classifier trained only for open/closed encodes the identity of people it never saw: its features identify them \DefNoneZeroFeat\% of the time among groups of six or seven (chance \DefFeatChance\%), and even its two-dimensional output does so \DefNoneZeroOut\% of the time. Downsampling, blurring and adding noise to the images cost eye-state accuracy, while a retrained attacker still identifies at least \DefNoiseTwentyFiveImg\% of the defended images among 31 people, and adversarial identity removal keeps eye-state accuracy but only partly removes identity from the features. Eye crops used for driver monitoring should therefore be treated as biometric data; we release our evaluation protocol.
\end{abstract}


\section{Introduction}
\label{sec:intro}
Driver monitoring has moved from premium options to regulation. In the European Union, new vehicles must be equipped with driver drowsiness and attention warning and advanced driver distraction warning~\cite{eu2019gsr}, and these systems typically observe the driver's face and eyes with a near-infrared (NIR) camera, which works day and night. A basic signal in these systems is the state of the eyes: whether they are open or closed, how often and how long the driver blinks. Eye-state classifiers operate on small crops around each eye, often only $64\times64$ pixels or fewer.

\begin{figure}[t]
\centering
\includegraphics[width=\columnwidth]{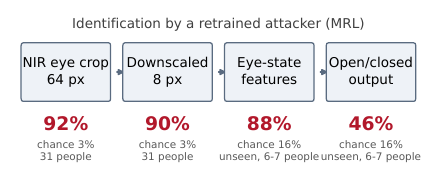}
\caption{Identity leaks at every stage of an eye-state pipeline. Identification accuracy of a retrained attacker on MRL Eye: from eye crops at 64 and 8 pixels (within session, 31 people), and from the features and the two-dimensional output of an eye-state model (people the model never saw, groups of six or seven, hence the higher chance level).}
\label{fig:surfaces}
\end{figure}

Such crops look harmless: they show little of the face and are processed to answer a single question, open or closed. The regulation acknowledges the privacy risk and requires these systems not to retain data beyond what the closed-loop system needs, not to make it available to third parties, and to delete it immediately after processing~\cite{eu2019gsr}. In practice, however, eye images and the features computed from them leave this loop in many ways: they are collected to develop and validate models, logged when a warning is disputed, processed by aftermarket and fleet-management systems outside the type-approval regime, or sent to a server for analysis. If these crops identify the driver, they are biometric data in the sense of the GDPR, which treats biometric data used to identify a person as a special category~\cite{eu2016gdpr}. Figure~\ref{fig:surfaces} shows that they do, at every stage of an eye-state pipeline.

The periocular region is known to carry identity in both visible and NIR light~\cite{park2009periocular,hollingsworth2012periocular}, and recent work shows that eye images from head-mounted cameras identify their wearers~\cite{vimalkanth2026lensless} and that obfuscating the iris trades privacy against gaze utility~\cite{wang2025iris,gupta2026privateeyes}. These studies concern high-resolution near-eye images in virtual and augmented reality, with gaze estimation or segmentation as the task to preserve. It remains open how identifiable the low-resolution eye crops of driver monitoring are, whether closed eyes or low resolution protect identity, whether a model trained only for eye state leaks identity through its features, and what protecting identity costs in eye-state accuracy when the attacker adapts to the defence. We address three research questions:
\begin{itemize}
  \item \textbf{RQ1:} How identifiable are NIR eye crops used for eye-state detection, for open and closed eyes, with and without glasses, across recordings, and at low resolution?
  \item \textbf{RQ2:} Does an eye-state classifier encode identity in its features?
  \item \textbf{RQ3:} Which defences reduce identity leakage, and at what cost in eye-state accuracy, against an attacker retrained on defended data?
\end{itemize}
Our contributions are:
\begin{enumerate}
  \item An identity attack on NIR eye crops on two datasets, with temporal-block, cross-condition and cross-recording protocols, an acquisition-cue baseline and open-set verification. Within a session, eye crops are identified \MrlWithinSixtyFour\% of the time among 31 people, still \MrlWithinEight\% at $8\times8$ pixels, closed eyes as often as open ones, and across recordings made at different places \LpwRecordingsSixtyFour\% of the time among 22 people; removing acquisition cues does not reduce identification.
  \item Evidence that an eye-state classifier encodes the identity of people it was never trained on, in its features (\DefNoneZeroFeat\% among groups of six or seven, chance \DefFeatChance\%) and even in its two-dimensional output (\DefNoneZeroOut\%).
  \item A privacy--utility comparison of image- and feature-level defences, measured on unseen people and against attackers retrained on defended data: image degradation costs eye-state accuracy without protecting identity, and adversarial removal protects only partly.
\end{enumerate}
We release the code and protocols so that other driver-monitoring models can be audited in the same way.

\section{Related Work}
\label{sec:related}
\subsection{Periocular Biometrics}
Periocular recognition identifies people from the region around the eye, including the eyelids, eyelashes and eyebrows. It was first shown to be feasible in visible light~\cite{park2009periocular}, and later compared between NIR and visible light for both humans and machines~\cite{hollingsworth2012periocular}. This literature treats the eye region as a biometric to be exploited; we ask the reverse question for images that were captured for a different purpose, at lower resolution, and partly with closed eyes.

\subsection{Privacy of Eye-Tracking Data}
Eye tracking has raised privacy concerns mostly in virtual and augmented reality. Gaze signals themselves identify users, and privacy mechanisms have been proposed for streaming them~\cite{davidjohn2021streaming}. For eye images from head-mounted cameras, defocus blur degrades iris authentication~\cite{john2019eyeveil}, and a benchmark of blurring, noise, downsampling, rubber-sheet replacement and iris style transfer found that no method balances privacy, utility and computation in all cases~\cite{wang2025iris}; its identity models were trained on clean images and frozen, so they did not adapt to the defences. PrivateEyes re-synthesises eye images with a diffusion model to remove iris identity while preserving gaze~\cite{gupta2026privateeyes}. Closest to our attack, Vimalkanth and Mitra audit identity leakage along a simulated lensless gaze pipeline and identify 97.7\% of original eye crops among 36 people; they find that acquisition cues alone reach 95.5\% and that their protocol cannot separate ocular biometrics from such cues, and they leave open-set recognition and defences out of scope~\cite{vimalkanth2026lensless}. All of these works use high-resolution near-eye images and gaze or segmentation as utility. We study remote NIR crops as used for driver eye state, measure the eye-state cost of defences on unseen people, attack every defence with a retrained attacker, and separate the eye region from acquisition cues by removing the cues from the attacker's input.

\subsection{Removing Identity from Representations}
Domain-adversarial training with a gradient reversal layer learns features that are useful for a task but uninformative about a nuisance variable~\cite{ganin2016dann}, and has been used to remove protected attributes from representations. Such removal is often incomplete: a new attacker trained on the frozen representation recovers much of the attribute~\cite{elazar2018adversarial}. We therefore evaluate adversarial identity removal in the eye-state model, like every other defence, with an attacker trained after the defence is fixed.

\section{Method}
\label{sec:method}
\subsection{Data}
\textbf{MRL Eye}~\cite{fusek2018mrl} contains 84,898 NIR eye crops of 37 people, recorded with three sensors and annotated with eye state, glasses, reflections and lighting. Because 35 of the 37 people were recorded with a single sensor, an attacker could recognise the camera instead of the eye. We therefore use the 31 people recorded only with sensor~01, with at most 1,200 images each spread evenly over the person's image sequence (29,013 images).
\textbf{LPW}~\cite{tonsen2016lpw} contains infrared videos from a head-mounted eye camera ($640\times480$ pixels, 95 frames per second) of 22 people, with three recordings each at different indoor and outdoor locations. We use every tenth frame (13,087 frames), cropped to $320\times320$ pixels around the annotated pupil, as an eye detector would. LPW has no eye-state labels, so we use it for identity only.
All images are converted to grayscale and resized to $64\times64$ pixels; the attacker receives them at 64, 32, 16 or 8 pixels.

\subsection{Threat Model}
The attacker obtains eye images produced by a driver-monitoring pipeline, for example because they are logged for model improvement, sent to a server or leaked, and knows how the pipeline works. In the \emph{closed-set} setting, the attacker has labelled images of the drivers of interest, as a fleet operator or a household sharing a car would, and identifies new images. In the \emph{open-set} setting, the attacker has labelled images of other people only and must decide whether two images show the same unseen person. Section~\ref{sec:rq2} extends the threat to the features of an eye-state model.

\subsection{Attacks}
Attackers receive raw pixels, the 576-dimensional features of a frozen ImageNet-pretrained MobileNetV3-Small~\cite{howard2019mobilenetv3}, or the 384-dimensional features of a frozen DINOv2 ViT-S/14~\cite{oquab2024dinov2}, a general-purpose foundation model anyone can download, and train a linear or a one-hidden-layer MLP classifier on them. A further attacker fine-tunes MobileNetV3-Small end to end for identity. Every attacker is trained on images at the resolution it attacks.
\emph{Protocols.} Neighbouring frames are nearly identical, and random image splits inflate identification~\cite{vimalkanth2026lensless}. We therefore split each person's image sequence (MRL) or each recording (LPW) into four contiguous blocks, enrol on three and identify the fourth (\emph{within session}). Harder tests enrol on one condition and identify the other: open versus closed eyes (29 MRL people with both), with versus without glasses (10 people with both), and across LPW recordings (enrol on two recordings, identify in the third).
\emph{Acquisition-cue baseline.} Following~\cite{vimalkanth2026lensless}, an attacker that sees only acquisition statistics (mean, standard deviation and five percentiles of the intensity, the native crop size, and for LPW the crop position) measures how much identity comes from how an image was captured rather than from the eye. Conversely, the \emph{eye-only} attacker first removes from its input everything an affine function of these statistics explains, fitted on the enrolment images only, and then identifies.
\emph{Open set.} In five random splits, half of the people train an embedding (the hidden layer of an MLP probe or the fine-tuned CNN; frozen CNN and DINOv2 features need no training) and the other half are verified by cosine similarity; genuine pairs come from different blocks or recordings. We report the equal error rate (EER) and the true acceptance rate at a false acceptance rate of 1\% (TAR@1\%).
For each test and resolution we report the strongest attacker, i.e.\ the highest mean accuracy over folds. This choice is made on the evaluation folds and is therefore slightly optimistic for any single attacker.

\subsection{Eye-State Model and Defences}
\emph{Eye-state model.} We train MobileNetV3-Small~\cite{howard2019mobilenetv3} (ImageNet-pretrained, grayscale $64\times64$ input) to classify open versus closed eyes on the MRL identity set, with eight epochs of AdamW (learning rate $3\cdot10^{-4}$), random shifts and brightness and contrast jitter, and BatchNorm statistics recomputed after training. Utility is measured on people the model never saw: the 31 people are split into five folds of six or seven, and each fold is tested with a model trained on the others. We report balanced accuracy and the expected calibration error (ECE, 15 bins).
\emph{Defences.} Image-level defences are applied before an image is released or used: downsampling to 32, 16 or 8 pixels, Gaussian blur ($\sigma$ = 1, 2, 4 pixels) and additive Gaussian noise ($\sigma$ = 10, 25 grey levels); the eye-state model is retrained on the defended images. The feature-level defence is adversarial identity removal~\cite{ganin2016dann}: an identity classifier over the training people is attached to the pooled features through a gradient reversal layer (weight $\lambda$ = 0.3 or 1, ramped up during training), so the features are trained to be useful for eye state and useless for identity.
\emph{Attacks on defences.} Every attacker is trained after the defence is fixed, on defended data. Released images are attacked within a session (temporal blocks, 31 people) by a fine-tuned CNN and by frozen CNN features with an MLP. The 576-dimensional pooled features and the two-dimensional output of each fold's eye-state model are attacked with linear and MLP probes among that fold's unseen people (temporal blocks, six or seven people), and the features additionally among the people the model was trained on.

\section{Results}
\label{sec:results}
\subsection{RQ1: How Identifiable Are the Eye Crops?}

\begin{table}[t]
\centering
\caption{Closed-set identification accuracy (\%) of the strongest attacker at each resolution, the acquisition-cue baseline (Cues) and chance.}
\label{tab:attack}
\resizebox{\columnwidth}{!}{\input{tables/attack}}
\end{table}

\begin{table}[t]
\centering
\caption{Open-set verification of people unseen by the attacker (\%): equal error rate at 64, 16 and 8 pixels, true acceptance rate at 1\% false acceptance, and the cue baseline.}
\label{tab:verification}
\resizebox{\columnwidth}{!}{\input{tables/verification}}
\end{table}

\begin{figure}[t]
\centering
\includegraphics[width=\columnwidth]{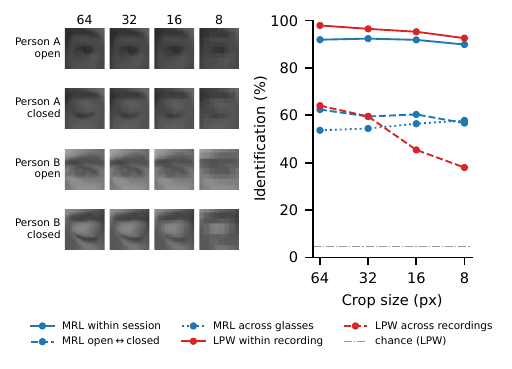}
\caption{Left: two MRL Eye people with open and closed eyes at the resolutions the attacker receives (true pixel grid). Right: identification by the strongest retrained attacker against crop size, for each test; chance is \MrlWithinChance\% for MRL within session and \LpwRecordingsChance\% for LPW.}
\label{fig:resolution}
\end{figure}

\emph{Eye crops identify their owner.} Within a session, the strongest attacker identifies \MrlWithinSixtyFour\% of MRL eye crops among 31 people (chance \MrlWithinChance\%) and \LpwWithinSixtyFour\% of LPW frames among 22 people (Table~\ref{tab:attack}).
\emph{Low resolution does not help} when the attacker is trained on low-resolution images: at $8\times8$ pixels, where an eye crop is a handful of grey blocks (Fig.~\ref{fig:resolution}, left), identification remains at \MrlWithinEight\% on MRL and \LpwWithinEight\% on LPW (Fig.~\ref{fig:resolution}, right). Only across LPW recordings does identification fall clearly with resolution.

\emph{Closed eyes are not safer.} On MRL, closed eyes are identified as often as open ones (\MrlClosedSixtyFour\% versus \MrlOpenSixtyFour\% at 64 pixels). Identity also transfers across eye state (enrolled on open eyes, identified with closed eyes and vice versa: \MrlEyeStateSixtyFour\%) and across eyewear (\MrlGlassesSixtyFour\%, chance \MrlGlassesChance\%).

\emph{It is the eye, not only the recording.} On MRL, an attacker that sees only acquisition statistics already reaches \MrlWithinCues\% within a session, as reported for near-eye cameras~\cite{vimalkanth2026lensless}. Removing these statistics from the input, however, leaves identification unchanged (\MrlWithinEyeOnlySixtyFour\% eye-only), so the eye region itself carries the identity. Only across eyewear does the eye-only attacker lose ground (\MrlGlassesEyeOnlySixtyFour\% instead of \MrlGlassesSixtyFour\%). The cleanest test is LPW across recordings, made at different places and in different light: the cue attacker stays close to chance (\LpwRecordingsCues\% versus \LpwRecordingsChance\%), while the eye-image attacker identifies \LpwRecordingsSixtyFour\% of frames at 64 pixels (\LpwRecordingsEyeOnlySixtyFour\% eye-only) and \LpwRecordingsEight\% at 8 pixels. In almost every test, the strongest attacker is the frozen foundation model with a small classifier; fine-tuning a CNN on the few enrolment images does worse.

\emph{Open set.} Verifying people the attacker has never seen is much harder with embeddings learned from only half of the 31 or 22 people (Table~\ref{tab:verification}): the best EER is \MrlEERSixtyFour\% on MRL, close to the cue baseline (\MrlCuesEER\%), and \LpwEERSixtyFour\% on LPW, where cues are at chance (\LpwCuesEER\%). These numbers are a lower bound: an attacker with a periocular model trained on many identities would do better.

\subsection{RQ2: Identity Inside Eye-State Models}
\label{sec:rq2}
\begin{table}[t]
\centering
\caption{Defences: eye-state balanced accuracy and ECE on unseen people, and identification (\%) by attackers retrained on defended data, from the released images (31 people), from the eye-state features of unseen people (six or seven per fold) and of the training people (linear probe), and from the two-dimensional output. Adversarial removal leaves the images unchanged (value of ``None'' in parentheses).}
\label{tab:defences}
\resizebox{\columnwidth}{!}{\input{tables/defences}}
\end{table}

Without any defence, the eye-state model reaches \DefNoneZeroEye\% balanced accuracy on people it never saw (Table~\ref{tab:defences}, first row). Its pooled features identify those same unseen people \DefNoneZeroFeat\% of the time (chance \DefFeatChance\%). The features of a generic ImageNet network identify them even more often on the same groups (\BaselineFeatMlp\%), so training for eye state removes some identity from the representation, but far from all of it. Among the people it was trained on, a linear probe identifies \DefNoneZeroFeatSeen\% (chance \DefSeenChance\%). Even the two-dimensional output, the only thing an eye-state system needs to report, identifies unseen people \DefNoneZeroOut\% of the time, presumably because people differ in how open their eyes typically are and in how confidently the model classifies them.

\subsection{RQ3: Privacy--Utility Trade-off}

\begin{figure}[t]
\centering
\includegraphics[width=\columnwidth]{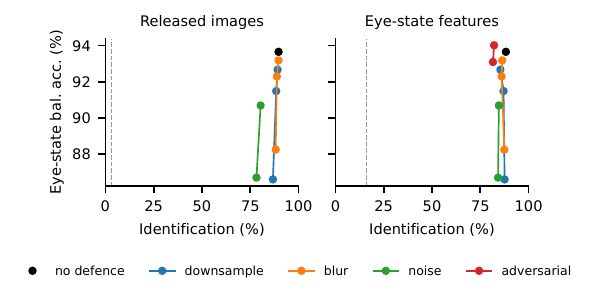}
\caption{Privacy--utility trade-off: eye-state balanced accuracy on unseen people against identification by a retrained attacker, from the released images (left) and from the eye-state features of unseen people (right). Lines connect strengths of one defence; dashed: chance.}
\label{fig:frontier}
\end{figure}

\emph{Degrading the images does not protect identity} (Table~\ref{tab:defences}, Fig.~\ref{fig:frontier}). At the strongest setting of each image defence, the retrained attacker still identifies \DefDownEightImg\% (8 pixels), \DefBlurFourImg\% (blur) and \DefNoiseTwentyFiveImg\% (noise) of the released images among 31 people (chance \DefImgChance\%), and the features of the retrained eye-state models still identify \DefDownEightFeat\%, \DefBlurFourFeat\% and \DefNoiseTwentyFiveFeat\% of unseen people. Meanwhile, eye-state balanced accuracy falls from \DefNoneZeroEye\% to \DefDownEightEye\%, \DefBlurFourEye\% and \DefNoiseTwentyFiveEye\%, and calibration worsens (ECE up to \DefDownEightECE\%). Image degradation thus moves the system down, not left, in Fig.~\ref{fig:frontier}.

\emph{Adversarial removal helps only partly.} It keeps eye-state accuracy (\DefAdvHighEye\% at $\lambda=1$) and calibration, and it lowers identification of the training people from their features (\DefAdvHighFeatSeen\% instead of \DefNoneZeroFeatSeen\%), the people the adversary saw. For unseen people, the reduction is small (\DefAdvHighFeat\% instead of \DefNoneZeroFeat\%, chance \DefFeatChance\%), as expected when a retrained attacker probes the frozen features~\cite{elazar2018adversarial}: removing the identities seen in training does not remove the ability to tell new people apart. None of the defences we tested comes close to chance without a large loss of eye-state accuracy.

\section{Discussion}
\label{sec:discussion}
\subsection{Implications for Driver-Monitoring Design}
\emph{Eye crops and eye-state features are biometric data.} Our attacks identify drivers from single NIR eye crops with high accuracy, from closed eyes as well as open ones, and from the internal features of a model that was trained only to tell open from closed. Treating these signals as anonymous because they are small, or because the model ``only'' predicts eye state, is not justified. This supports the closed-loop design that EU type-approval already requires for drowsiness and distraction warning~\cite{eu2019gsr}: crops and features should be processed in the vehicle and discarded, and any collection for development, logging or remote analysis should be handled as processing of biometric data~\cite{eu2016gdpr}, with consent and safeguards.

\emph{Low resolution is not a privacy measure.} Reducing the crop to $8\times8$ pixels barely changes identification by an attacker who trains on such crops (Table~\ref{tab:attack}), while it costs eye-state accuracy (Table~\ref{tab:defences}). The same holds for blur and noise. Arguments that a system ``only stores low-resolution or blurred eye images'' should therefore not be accepted as evidence of anonymity. Adversarial training reduces identity mainly for the people seen in training, so it is not a guarantee for new drivers either; stronger protection will need learned re-synthesis~\cite{gupta2026privateeyes}, formal guarantees, or, simplest, not letting crops and features leave the vehicle.

\emph{Outputs are not free of identity either.} Even the two-dimensional output of the eye-state model identifies people above chance, presumably because people differ in how open their eyes typically are and in how confidently the model classifies them. In our data the output alone identifies \DefNoneZeroOut\% of unseen people among six or seven (chance \DefFeatChance\%). Logging eye-state time series for fleet analytics may thus also allow re-identification, especially when aggregated over time.

\emph{Audit with adaptive and foundation-model attackers.} The strongest attacker in almost every test was a frozen, freely available foundation model with a small classifier on top, not a network trained for the purpose. Privacy claims for driver-monitoring data should therefore be tested against such off-the-shelf attackers, and every defence should be evaluated with an attacker retrained on the defended data rather than with a model trained on clean images.

\subsection{Limitations}
Our evidence comes from two public datasets with 31 and 22 people. Closed-set identification among a few dozen people is easier than identification in a large population, while open-set verification with embeddings learned from about a dozen people is much harder than for an attacker with a periocular model trained on many identities; the true risk lies between the two settings we report. MRL Eye images carry acquisition cues, which we control for but cannot remove from the data; LPW recordings come from a head-mounted camera rather than a remote in-cabin camera, and its three recordings per person may share a day and a headset placement. We report the strongest of several attackers per test, selected on the evaluation folds, which is slightly optimistic for any single attacker. Finally, we studied one eye-state architecture and a limited set of defences; learned anonymisation such as image re-synthesis~\cite{gupta2026privateeyes} was out of scope.

\subsection{Ethics}
We use public datasets collected with consent for eye-tracking research, in line with their licences (LPW: CC BY-NC-SA~4.0). The example crops in Fig.~\ref{fig:resolution} come from the public MRL Eye dataset and are not linked to names. Identity models were trained only to measure risk; we do not release them or any identity-linked derived data, and we report aggregate results only.

\section{Conclusion}
\label{sec:conclusion}
Near-infrared eye crops captured for driver monitoring identify the driver. Within a session, a retrained attacker identifies \MrlWithinSixtyFour\% of MRL eye crops among 31 people, \MrlWithinEight\% at $8\times8$ pixels, and closed eyes as well as open ones; across recordings made at different places, it identifies \LpwRecordingsSixtyFour\% of LPW frames among 22 people, and removing acquisition cues does not reduce these numbers. An eye-state classifier encodes the identity of people it never saw in its features, and even its outputs leak identity above chance. Downsampling, blur and noise cost eye-state accuracy without protecting identity against a retrained attacker, and adversarial identity removal protects mainly the people seen in training. Driver-monitoring systems should therefore treat eye crops, features and logs as biometric data and keep them inside the vehicle. We release our attack and evaluation protocol so that other driver-monitoring models can be audited in the same way.

\ifcameraready
\section*{Acknowledgment}
This work was funded by the European Union -- NextGenerationEU within the institutional research project of Juraj Dobrila University of Pula (DMM (Driver Monitoring Model) -- Development of a model for monitoring driver attention and fatigue using artificial intelligence, project number IIP\_UNIPU\_010150). The views and opinions expressed are solely those of the author and do not necessarily reflect the official positions of the European Union or the European Commission. Neither the European Union nor the European Commission can be held responsible for them.
\fi

\bibliographystyle{IEEEtran}
\bibliography{references}

\end{document}

%% file: tables/numbers.tex
\newcommand{\MrlWithinSixtyFour}{91.9}
\newcommand{\MrlWithinEyeOnlySixtyFour}{92.2}

\newcommand{\MrlWithinEight}{89.9}

\newcommand{\MrlWithinCues}{63.9}
\newcommand{\MrlWithinChance}{3.2}
\newcommand{\MrlEyeStateSixtyFour}{62.5}

\newcommand{\MrlGlassesSixtyFour}{53.7}
\newcommand{\MrlGlassesEyeOnlySixtyFour}{44.1}

\newcommand{\MrlGlassesChance}{10.0}
\newcommand{\LpwWithinSixtyFour}{98.0}

\newcommand{\LpwWithinEight}{92.6}

\newcommand{\LpwRecordingsSixtyFour}{64.1}
\newcommand{\LpwRecordingsEyeOnlySixtyFour}{66.2}

\newcommand{\LpwRecordingsEight}{38.0}

\newcommand{\LpwRecordingsCues}{10.9}
\newcommand{\LpwRecordingsChance}{4.5}
\newcommand{\MrlOpenSixtyFour}{91.1}
\newcommand{\MrlClosedSixtyFour}{93.8}

\newcommand{\MrlCuesEER}{25.8}
\newcommand{\MrlEERSixtyFour}{24.0}

\newcommand{\LpwCuesEER}{46.9}
\newcommand{\LpwEERSixtyFour}{35.9}

\newcommand{\BaselineFeatMlp}{95.4}
\newcommand{\DefNoneZeroEye}{93.7}

\newcommand{\DefNoneZeroFeat}{88.2}

\newcommand{\DefNoneZeroFeatSeen}{75.1}
\newcommand{\DefNoneZeroOut}{46.3}

\newcommand{\DefDownEightEye}{86.6}
\newcommand{\DefDownEightECE}{8.07}
\newcommand{\DefDownEightFeat}{87.6}

\newcommand{\DefDownEightImg}{86.7}

\newcommand{\DefBlurFourEye}{88.3}

\newcommand{\DefBlurFourFeat}{87.4}

\newcommand{\DefBlurFourImg}{88.2}

\newcommand{\DefNoiseTwentyFiveEye}{86.7}

\newcommand{\DefNoiseTwentyFiveFeat}{84.2}

\newcommand{\DefNoiseTwentyFiveImg}{78.2}

\newcommand{\DefAdvHighEye}{93.1}

\newcommand{\DefAdvHighFeat}{81.6}

\newcommand{\DefAdvHighFeatSeen}{53.5}

\newcommand{\DefFeatChance}{16.2}
\newcommand{\DefSeenChance}{4.0}
\newcommand{\DefImgChance}{3.2}

%% file: tables/attack.tex
\begin{tabular}{llccccccc}
\toprule
& & \multicolumn{4}{c}{Strongest attacker, px} & & & \\
Data & Test & 64 & 32 & 16 & 8 & Cues & Eye only & Chance \\
\midrule
MRL & within session & 91.9 & 92.4 & 91.9 & 89.9 & 63.9 & 92.2 & 3.2 \\
 & open $\leftrightarrow$ closed eyes & 62.5 & 59.5 & 60.4 & 56.7 & 40.7 & 57.5 & 3.4 \\
 & with $\leftrightarrow$ without glasses & 53.7 & 54.4 & 56.5 & 57.8 & 42.7 & 44.1 & 10.0 \\
\midrule
LPW & within recording & 98.0 & 96.5 & 95.3 & 92.6 & 64.4 & 97.5 & 4.5 \\
 & across recordings & 64.1 & 59.5 & 45.4 & 38.0 & 10.9 & 66.2 & 4.5 \\
\bottomrule
\end{tabular}

%% file: tables/verification.tex
\begin{tabular}{lccccc}
\toprule
Data & EER 64 & EER 16 & EER 8 & TAR@1\% (64) & Cues EER \\
\midrule
MRL & 24.0 & 27.3 & 28.0 & 20.4 & 25.8 \\
LPW & 35.9 & 38.8 & 37.8 & 11.1 & 46.9 \\
\bottomrule
\end{tabular}

%% file: tables/defences.tex
\begin{tabular}{lcccccc}
\toprule
& \multicolumn{2}{c}{Eye state} & \multicolumn{4}{c}{Identification} \\
\cmidrule(lr){2-3}\cmidrule(lr){4-7}
Defence & Bal.\ acc. & ECE & Images & Features & Feat.\ (train) & Outputs \\
\midrule
None & 93.7 & 4.25 & 89.6 & 88.2 & 75.1 & 46.3 \\
Downsample 32 px & 92.7 & 4.80 & 89.1 & 85.4 & 74.1 & 45.6 \\
Downsample 16 px & 91.5 & 5.60 & 88.4 & 87.0 & 74.9 & 41.1 \\
Downsample 8 px & 86.6 & 8.07 & 86.7 & 87.6 & 74.9 & 37.9 \\
Blur $\sigma{=}1$ & 93.2 & 4.61 & 89.6 & 86.3 & 73.0 & 44.5 \\
Blur $\sigma{=}2$ & 92.3 & 5.08 & 88.8 & 86.0 & 74.0 & 42.6 \\
Blur $\sigma{=}4$ & 88.3 & 7.53 & 88.2 & 87.4 & 74.5 & 40.3 \\
Noise $\sigma{=}10$ & 90.7 & 5.45 & 80.3 & 84.6 & 69.9 & 42.7 \\
Noise $\sigma{=}25$ & 86.7 & 7.29 & 78.2 & 84.2 & 68.0 & 38.5 \\
Adversarial $\lambda{=}0.3$ & 94.0 & 3.38 & (89.6) & 82.1 & 56.3 & 43.2 \\
Adversarial $\lambda{=}1$ & 93.1 & 3.85 & (89.6) & 81.6 & 53.5 & 45.6 \\
\midrule
Chance &  &  & 3.2 & 16.2 & 4.0 & 16.2 \\
\bottomrule
\end{tabular}